\documentclass[lettersize,journal]{IEEEtran}
\usepackage{amsmath,amsfonts}
\usepackage{algorithmic}
\usepackage{algorithm}
\usepackage{array}
\usepackage[caption=false,font=normalsize,labelfont=sf,textfont=sf]{subfig}
\usepackage{textcomp}
\usepackage{stfloats}
\usepackage{url}
\usepackage{verbatim}
\usepackage{graphicx}
\usepackage{cite}
\usepackage{booktabs}
\usepackage{multirow}
\usepackage{amssymb}
\usepackage{graphicx}
\usepackage[table]{xcolor}
\usepackage{booktabs}

\definecolor{clsCeiling}{HTML}{D62728}
\definecolor{clsFloor}{HTML}{2CA02C}
\definecolor{clsWall}{HTML}{9EDAE5}
\definecolor{clsWindow}{HTML}{729ECE}
\definecolor{clsChair}{HTML}{C7C950}
\definecolor{clsBed}{HTML}{FFBB78}
\definecolor{clsSofa}{HTML}{9467BD}
\definecolor{clsTable}{HTML}{1F77B4}
\definecolor{clsTV}{HTML}{9BBD28}
\definecolor{clsFurniture}{HTML}{FF7F0E}
\definecolor{clsObjects}{HTML}{C5B0D5}

\definecolor{oursblue}{HTML}{E5EFF7}
\definecolor{oursorange}{HTML}{FBEBDD}
\definecolor{oursgray}{HTML}{EEEEEE}
\newcommand{\classheader}[2]{%
    \rotatebox{90}{%
        \makebox[5.6em][l]{%
            \textcolor{#1}{\rule{1.1ex}{1.1ex}}%
            \hspace{0.35em}\textbf{#2}%
        }%
    }%
}

\begin{document}

\title{STAROcc: Structural Semantic Attraction-Resistant Modeling for Indoor Open-Vocabulary Occupancy Prediction}

\author{Hang~Li,
        Zhiwei~Xu,~\IEEEmembership{Member,~IEEE,}
        Xianda~Li,
        Zhenning~Shi,\\
        Panlong~Tan,
        and Tao~Li,~\IEEEmembership{Member,~IEEE}%$% <-this % stops a space
        % <-this % stops a spac
\thanks{This work was supported by the Advanced Materials
National Science and Technology Major Project under
Grant 2024ZD0607800 and by the Beijing-Tianjin-Hebei
Natural Science Foundation Cooperation Project under
Grant 25JJJJC0016.
\textit{(Corresponding authors: Zhiwei Xu and Tao Li.)}}

\thanks{H. Li, Z. Shi, and T. Li are with the College of
Computer Science, Nankai University, Tianjin 300350,
China, and also with the Key Laboratory of Data and
Intelligent System Security, Ministry of Education,
Nankai University, Tianjin 300350, China
(e-mail: lihangnk@mail.nankai.edu.cn;
shizhenning@mail.nankai.edu.cn; litao@nankai.edu.cn).}

\thanks{Z. Xu is with the Haihe Laboratory of Information
Technology Application Innovation, Tianjin 300450, China,
and also with the Institute of Computing Technology,
Chinese Academy of Sciences, Beijing 100190, China
(e-mail: xuzhiwei2001@ict.ac.cn).}

\thanks{X. Li is with the University
of Bologna, Bologna 40126, Italy
(e-mail: xianda.li@studio.unibo.it).}

\thanks{P. Tan is with the Haihe Laboratory of Information
Technology Application Innovation, Tianjin 300450, China
(e-mail: tanpl@nankai.edu.cn).}
}%



\maketitle

\begin{abstract}
Open-vocabulary 3D occupancy prediction enables embodied robots
to perceive navigable space and diverse object semantics. Under geometry-only supervision, Gaussian-based methods
learn dense occupancy from binary occupancy labels while transferring
semantics from pretrained vision-language models. However, semantic
predictions of objects adjacent to walls and floors are systematically
biased toward these structural surfaces, a directional failure termed
\emph{structural semantic attraction}.
To address this problem, we propose \emph{STAROcc}.
Semantic-Anchored Gaussian Expansion constructs asymmetric ray-wise
geometric support on both sides of the estimated surface while
preserving image-aligned semantic centers, improving robustness to
monocular depth uncertainty. Multi-view Attraction-aware Semantic
Calibration exploits multi-view consistency and region-level evidence
to recalibrate structurally biased Gaussian responses during training.
Finally, the Contrastive Set-Valued Taxonomy Decoder improves
fine-grained semantic coverage and inter-class discrimination
through contrastively selected semantic support sets.
Extensive experiments on the Mini and Full scales of the
Occ-ScanNet benchmark demonstrate the effectiveness of STAROcc
without voxel-wise 3D semantic supervision. STAROcc achieves
$62.29$ occupancy IoU and $25.23$ semantic mIoU on the Occ-ScanNet
dataset, while substantially reducing the structural attraction
rate from $55.61\%$ to $39.32\%$.
Quantitative zero-shot evaluation on the ReplicaOcc dataset
further demonstrates improved semantic prediction for
several unseen categories. Code will be released at \url{https://github.com/Leooncode/STAROcc}.
\end{abstract}


\section{Introduction}

Indoor embodied robots require dense understanding of 3D space and
object semantics for navigation, interaction, and
language-conditioned tasks~\cite{p49,p50,p31}. Conventional occupancy methods are restricted to predefined category sets and typically rely on voxel-wise 3D semantic supervision~\cite{p9,p10,p11,p12,p43,p51,p52}.
Open-vocabulary (OV) approaches alleviate these limitations by transferring vision--language knowledge into 3D occupancy representations without voxel-wise 3D semantic supervision~\cite{p13,p14,p1,p47}. Despite this progress, reliable open-vocabulary semantic prediction for dense 3D occupancy remains challenging, particularly in cluttered indoor regions
where objects are adjacent to walls and floors~\cite{p32,p33}.

\begin{figure}
    \centering
    \includegraphics[width=1\linewidth]{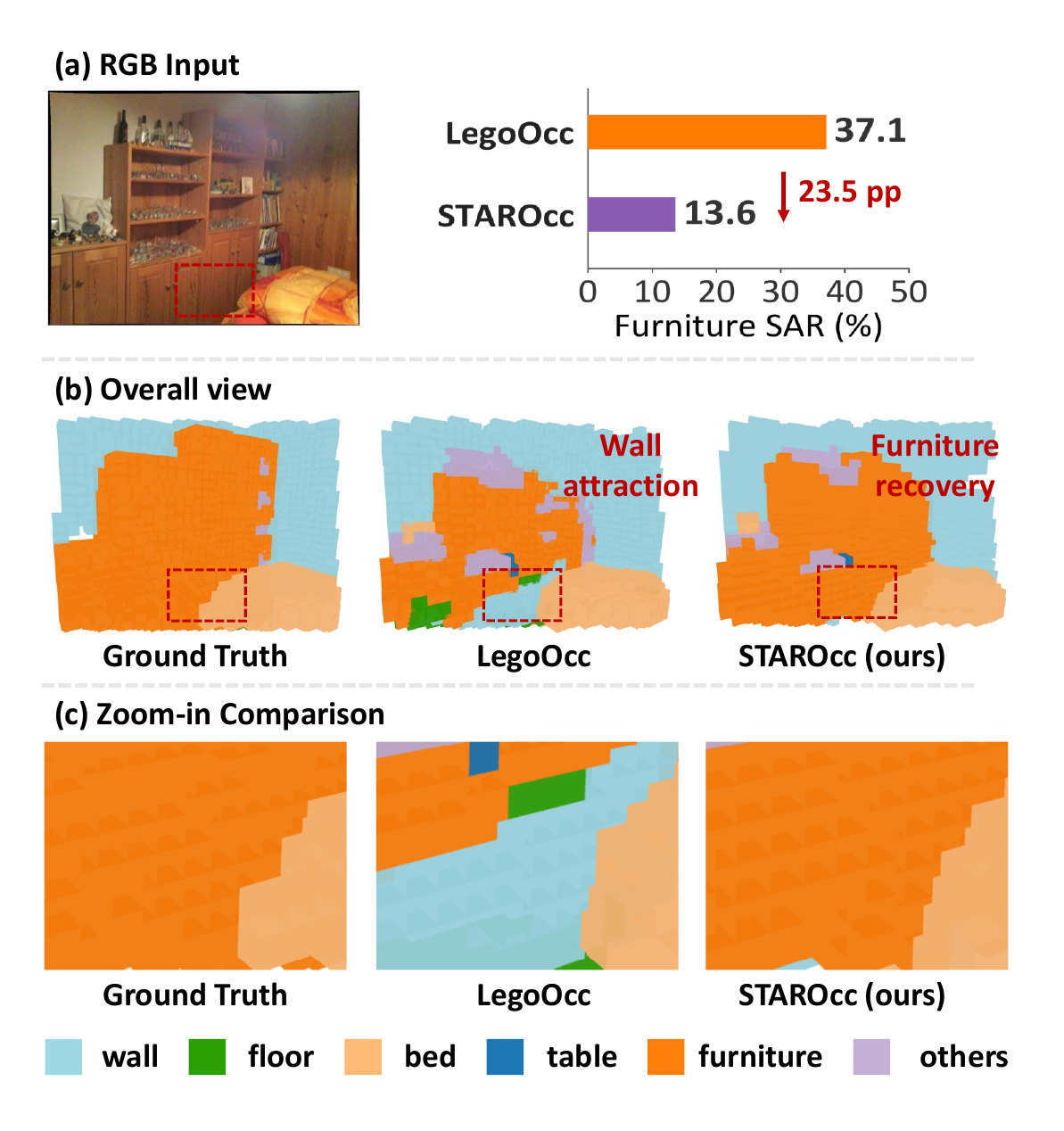}
    \caption{
    Motivation for STAROcc. Near dominant structural surfaces such as walls and floors, semantic predictions of non-structural objects are systematically attracted toward these surfaces. STAROcc reduces the structural attraction rate (SAR) and recovers object semantics in both overall and zoomed-in views.
}
    \label{fig:motivation}
\end{figure}

To investigate this failure, we conduct an error analysis
and observe that semantic predictions of non-structural
objects near dominant surfaces are systematically biased
toward \emph{wall} and \emph{floor}, as illustrated
in Fig.~\ref{fig:motivation}. We term this directional failure \emph{structural semantic attraction}. Unlike generic feature mixing~\cite{p30}, it captures a consistent semantic shift toward dominant structural categories. Our empirical analysis further reveals that such directional errors become increasingly pronounced
near object--structure boundaries. Several factors across the occupancy prediction pipeline may contribute to this failure. First, monocular depth errors introduce uncertainty into the spatial localization
of Gaussian primitives. Near object--structure boundaries, inaccurate Gaussian locations may cause image-derived object semantics to be aggregated into inappropriate spatial regions. Second, viewpoint variation, occlusion, and mixed context weaken the reliability of
vision--language features~\cite{p3,p33}, making object semantics more susceptible to interference from neighboring structural surfaces. Finally, single-prototype decoding provides insufficient semantic coverage for diverse object categories~\cite{p36}.

Accordingly, we propose \emph{STAROcc}, an indoor open-vocabulary
occupancy prediction framework resistant to structural semantic
attraction. STAROcc mitigates this failure throughout the occupancy prediction pipeline, from Gaussian initialization and semantic calibration to voxel-level category decoding. First, Semantic-Anchored Gaussian Expansion constructs asymmetric ray-wise geometric support on both sides of the estimated surface. By decoupling geometric and
semantic aggregation centers, it improves robustness to monocular depth uncertainty while preserving image-aligned semantic localization. Next, Multi-view Attraction-aware Semantic Calibration uses multi-view consistency and region-level evidence to identify and selectively calibrate structurally biased Gaussian features before Gaussian-to-voxel
aggregation. This calibration is performed only during training, preserving the single-image inference pipeline. Finally, the Contrastive Set-Valued Taxonomy Decoder decodes the aggregated
language-aligned voxel features using discriminative semantic support sets, improving fine-grained semantic coverage and inter-class discrimination.

Our main contributions are summarized as follows:
\begin{itemize}
    \item We identify and formalize \textit{structural semantic attraction}, a directional and boundary-dependent failure mode
    in indoor open-vocabulary occupancy prediction, where non-structural semantics are systematically biased toward dominant structural categories, and introduce the structural attraction rate (SAR) for quantitative diagnosis.

    \item We propose STAROcc, comprising Semantic-Anchored
    Gaussian Expansion (SAGE) for geometry--semantic decoupling,
    Multi-view Attraction-aware Semantic Calibration (MASC) for
    evidence-guided correction of structurally biased responses, and Contrastive Set-Valued Taxonomy Decoder (CSTD) for discriminative set-valued semantic decoding.

    \item Without voxel-wise 3D semantic supervision or
    additional trainable parameters, STAROcc achieves
    62.29 occupancy IoU and 25.23 semantic mIoU on the
    Occ-ScanNet benchmark, while substantially reducing
    SAR from 55.61\% to 39.32\%. Quantitative zero-shot
    evaluation on the ReplicaOcc dataset further demonstrates its
    open-vocabulary generalization capability.
    Extensive ablations and voxel-level analyses validate
    the effectiveness of STAROcc in mitigating structural
    semantic attraction.
\end{itemize}

\section{Related Work}

\subsection{Occupancy Prediction}
Vision-based occupancy prediction aims to reconstruct dense 3D geometry
and semantics from images. Existing methods explore various spatial
representations, including voxel grids and planar representations,
along with transformer-based architectures for 3D scene
modeling~\cite{p5,p8,p15,p16,p34,p37,p44,p45}. Monocular indoor methods such as MonoScene~\cite{p7} and ISO~\cite{p2} lift image or depth cues into volumetric space. More recently, Gaussian primitives have emerged as sparse alternatives to dense voxels~\cite{p27,p46}. GaussianFormer~\cite{p6} introduces 3D semantic Gaussians as an object-centric scene representation, while GaussianFormer-2~\cite{p22} further develops probabilistic Gaussian superposition for efficient occupancy prediction. For indoor embodied perception, EmbodiedOcc~\cite{p9} maintains an explicit Gaussian memory for progressive scene understanding, and EmbodiedOcc++~\cite{p10} improves Gaussian refinement through plane regularization and uncertainty-aware sampling.
SplatSSC~\cite{p12} introduces depth-guided Gaussian initialization
and decoupled aggregation to improve geometric and semantic prediction.
Related studies further explore feature encoding and transferable
visual geometry priors~\cite{p11,p25,p53}.

\subsection{Open-Vocabulary Occupancy Prediction}
Open-vocabulary perception transfers vision--language knowledge, such as CLIP~\cite{p17}, to 3D points and instances~\cite{p18,p19, p39,p48}. Beyond semantic recognition on observed surfaces, open-vocabulary
occupancy prediction requires joint reasoning about scene geometry
and semantics in both observed and unobserved regions. Dense occupancy methods including OVO~\cite{p20}, POP-3D~\cite{p13},
LOcc~\cite{p14}, and LangOcc~\cite{p21} distill or align
language-aware image features with volumetric representations. FreeOcc~\cite{p26} performs training-free embodied mapping using
SLAM-guided Gaussian maps. LegoOcc~\cite{p1} introduces language-embedded Gaussians for monocular indoor open-vocabulary occupancy prediction under geometry-only supervision. It employs an opacity-aware Poisson-based Gaussian-to-occupancy operator for volumetric aggregation and adopts progressive temperature decay to alleviate semantic feature
mixing during Gaussian splatting. Despite recent advances in open-vocabulary occupancy prediction~\cite{p40, p41, p42}, the directional semantic bias toward dominant structural categories near
object--structure boundaries remains underexplored.
Our work explicitly investigates this phenomenon and
develops a unified framework to mitigate structural
semantic attraction.

\section{Preliminaries and Problem Analysis}
\label{sec:preliminary}

\subsection{Problem Formulation}
Given a single RGB image $I$, indoor open-vocabulary
occupancy prediction aims to estimate the occupancy
state and semantic category of each voxel in 3D space.
Under geometry-only supervision, the model learns
3D occupancy from binary occupancy annotations
and acquires semantic knowledge from pretrained
vision--language models, without accessing voxel-wise
3D semantic annotations during training. We denote the scene by Gaussian primitives
$\mathcal{G}=\{\mathcal{G}_{i,k}\}_{i,k}$, where
$\mathcal{G}_{i,k}=(\boldsymbol{\mu}_{i,k},
\boldsymbol{\Sigma}_{i,k},\alpha_{i,k},\mathbf{f}_{i,k})$.
Here, $i$ indexes image-grid anchors, each associated with a camera ray, and $k\in\{0,\ldots,K-1\}$ indexes the depth hypotheses. Specifically, $\boldsymbol{\mu}_{i,k}$, $\boldsymbol{\Sigma}_{i,k}$,
$\alpha_{i,k}$, and $\mathbf{f}_{i,k}$ represent the Gaussian center,
covariance, opacity, and language-aligned semantic feature,
respectively~\cite{p27}. A Gaussian-to-voxel aggregator $\mathcal{A}$ produces the occupancy and language-aligned feature fields~\cite{p1}:
\begin{equation}
    (\mathbf{O},\mathbf{F})
    =\mathcal{A}(\mathcal{G}),\qquad
    \widehat{y}(\mathbf{x})
    =
    \arg\max_{c\in\mathcal{C}}
    s_c\!\left(\mathbf{F}(\mathbf{x})\right),
    \label{eq:ovocc_formulation}
\end{equation}
where $\mathbf{O}$ and $\mathbf{F}$ denote the voxel-wise
occupancy probability field and language-aligned feature
field, respectively. $\mathcal{C}$ denotes the target
semantic category set, and $s_c$ is the language-based
matching score for category $c \in \mathcal{C}$.
Semantic categories are decoded only for voxels predicted
as occupied. 

\begin{figure}[t]
    \centering
    \includegraphics[width=1\linewidth]{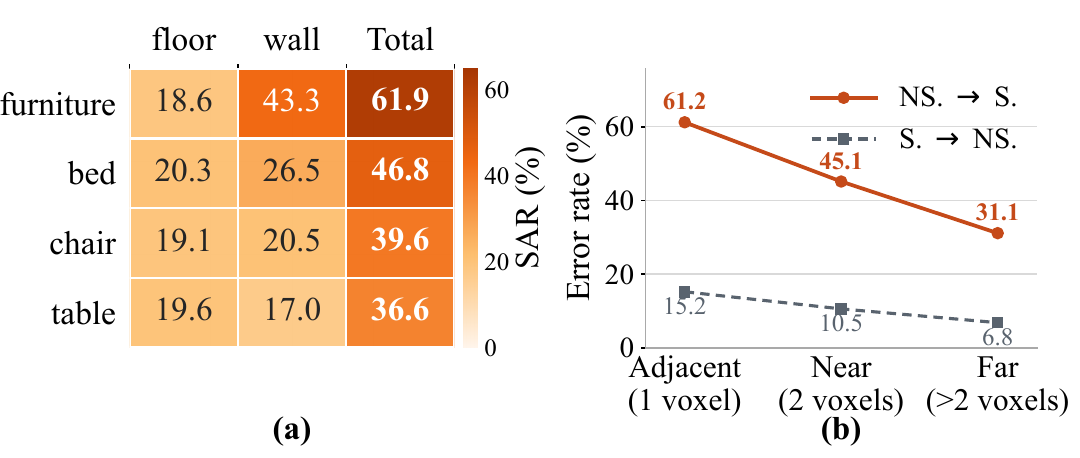}
    \caption{
Structural attraction analysis.
(a) Category-wise attraction toward the structural categories  \emph{floor} and \emph{wall}.
(b) Directional error rates at different distances from
object--structure boundaries.
}
    \label{fig:ssa}
\end{figure}

\subsection{Structural Semantic Attraction}
Let $\mathcal{C}_{s}\subset\mathcal{C}$ denote the set of dominant structural attractor categories, where $\mathcal{C}_{s}=\{\emph{wall},\emph{floor}\}$. We define the complementary category set as $\mathcal{C}_{ns}=\mathcal{C}\setminus\mathcal{C}_{s}$, which includes categories such as \emph{furniture}, \emph{chair}, \emph{table}, and \emph{bed}. This partition is based on empirical semantic attraction behavior rather than purely physical structural properties. Although \emph{ceiling} is physically structural, it exhibits substantially weaker attraction, accounting for only $0.23\%$
of voxels from other categories in our empirical analysis, and is therefore included in $\mathcal{C}_{ns}$. For convenience, we refer to categories in $\mathcal{C}_{ns}$ as non-structural categories
throughout this paper. We define \emph{structural semantic attraction} (SSA) as a directional failure mode in which the semantic predictions of non-structural voxels are systematically biased toward dominant structural categories in $\mathcal{C}_{s}$. This phenomenon is particularly pronounced for non-structural objects near object--structure boundaries, which separate occupied voxels belonging to structural categories $\mathcal{C}_{s}$ from those belonging to non-structural categories $\mathcal{C}_{ns}$.
To quantify this failure mode, let $\mathcal{X}_{ns}$ denote the set of valid occupied voxels whose annotated categories belong to $\mathcal{C}_{ns}$, and let $\widehat{y}(\mathbf{x})$ denote the predicted category at voxel $\mathbf{x}$. A metric, the structural attraction rate (SAR), is defined as
\begin{equation}
    \mathrm{SAR}
    =
    \frac{1}{|\mathcal{X}_{ns}|}
    \sum_{\mathbf{x}\in\mathcal{X}_{ns}}
    \mathbb{I}\!\left[
    \widehat{y}(\mathbf{x})\in\mathcal{C}_{s}
    \right]
    \label{eq:sar}
\end{equation}
where $\mathbb{I}[\cdot]$ denotes the indicator function. SAR measures the proportion of ground-truth non-structural voxels incorrectly predicted as dominant structural categories. A lower SAR indicates a reduced tendency toward structural attraction. To further assess semantic recovery, we complement SAR with semantic accuracy and voxel-level error transition analyses in our experiments. As shown in Fig.~\ref{fig:ssa}(a), representative non-structural categories exhibit substantial semantic attraction toward \emph{floor} and \emph{wall}, with SAR values ranging from $36.6\%$ to $61.9\%$. Notably, $43.3\%$ of furniture voxels are incorrectly predicted as walls, while another $18.6\%$ are predicted as floors. These observations reveal a consistent semantic bias toward dominant structural categories across diverse object categories.

\subsection{Observations and Insights}
To further investigate the spatial characteristics of structural semantic attraction, we analyze bidirectional semantic confusion at different distances from object--structure boundaries, as shown in Fig.~\ref{fig:ssa}(b). The distance to structural boundaries is measured
based on voxel neighborhoods, and voxels are grouped into three intervals: adjacent (1 voxel), near (2 voxels), and far ($>$ 2 voxels). Two observations emerge from this analysis. First, the non-structural-to-structural error rate increases from $31.1\%$ in distant regions to $61.2\%$ in adjacent regions, indicating strong boundary dependence. Second, this error rate consistently exceeds its reverse counterpart across all distance intervals. In adjacent regions, the non-structural-to-structural error rate reaches $61.2\%$, compared with only $15.2\%$ in the reverse direction. Together, these observations characterize SSA as a systematic, directional, and boundary-dependent failure mode in indoor open-vocabulary occupancy prediction. Therefore, accurately distinguishing non-structural objects near these boundaries is critical for improving occupancy prediction quality. This observation motivates the design of STAROcc: (1) geometric support near these boundaries should be enhanced without disrupting image-aligned semantics; (2) language-aligned
features should be strengthened with reliable semantic evidence before Gaussian-to-voxel aggregation; and (3) target categories should be decoded with discriminative semantic support sets.

\begin{figure*}
    \centering
    \includegraphics[width=1\linewidth]{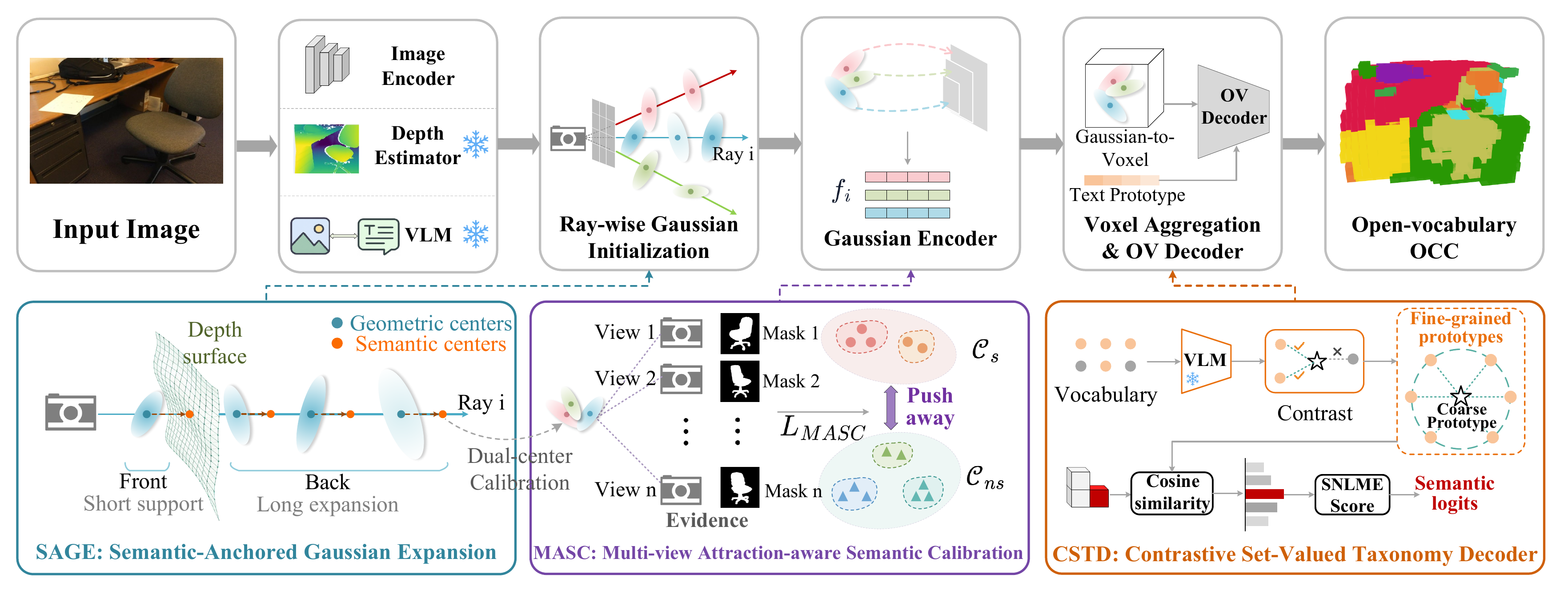}
    \caption{
    Overview of STAROcc. Given an input image, the framework initializes and encodes ray-wise Gaussian primitives, calibrates their semantic features before Gaussian-to-voxel aggregation, and decodes the aggregated voxel features into an open-vocabulary occupancy map. During Gaussian initialization, SAGE improves geometric support while preserving image-aligned semantic localization. During training, MASC suppresses structurally biased responses using neighboring posed views and SAM regions, while CSTD performs category decoding with contrastively selected semantic support sets.
    }
    \label{fig:framework}
\end{figure*}

\section{Method}

\subsection{Overall Architecture}

As illustrated in Fig.~\ref{fig:framework}, STAROcc builds upon
the Gaussian-based occupancy framework~\cite{p1}, which transforms a single input image into an open-vocabulary occupancy map through ray-wise Gaussian initialization, Gaussian encoding, Gaussian-to-voxel aggregation, and category decoding. To mitigate structural semantic attraction, STAROcc introduces three complementary components at the stages of Gaussian initialization, semantic feature learning, and
voxel-level category decoding, respectively. During Gaussian initialization, SAGE asymmetrically  expands geometric support on both sides of the estimated surface while preserving image-aligned semantic localization, thereby improving robustness to monocular depth uncertainty. The initialized Gaussian primitives are subsequently encoded. During training, MASC exploits multi-view consistency and region-level evidence to selectively calibrate structurally biased Gaussian semantic features before Gaussian-to-voxel aggregation. Finally, CSTD decodes the aggregated language-aligned voxel features using contrastively selected semantic support sets to produce the final open-vocabulary occupancy map. All three components are designed without introducing additional trainable parameters, while preserving
the single-image inference pipeline.

%First, Semantic-Anchored Gaussian Expansion (SAGE)
% separates geometric expansion from semantic localization, improving
% occupancy coverage while preserving image-aligned semantic evidence.
% Multi-view Attraction-aware Semantic Calibration (MASC) then exploits
% multi-view vision--language consistency and region-level evidence to
% recalibrate structurally biased Gaussian features. 

\subsection{Semantic-Anchored Gaussian Expansion}

Since monocular depth estimation~\cite{p3} provides only approximate surface depths, existing ray-wise Gaussian initialization methods~\cite{p1,p25} extend depth hypotheses behind the estimated surface. This one-sided expansion accommodates depth underestimation, but provides no support in front of the surface when the depth is overestimated. SAGE therefore initializes asymmetric Gaussian support on both sides of the estimated surface, improving geometric robustness to bidirectional depth errors.

Let $\widehat{\mathbf{D}}=\mathcal{D}(I)$ denote the predicted depth
map. For image anchor $i$ at pixel coordinate $\mathbf{u}_i$, we denote its estimated surface depth by $\widehat{d}_i=\widehat{\mathbf{D}}(\mathbf{u}_i)$ and the corresponding unit camera ray by $\mathbf{r}_i$.
Following the Gaussian generator~\cite{p25}, we predict a normalized ray-span factor $\gamma_i\in(0,1)$ from the anchor feature $\mathbf{h}_i$:
\begin{equation}
    \gamma_i = \sigma\left(\phi_{\gamma}(\mathbf{h}_i)\right),
    \qquad
    \Delta_i = d_{\max}\gamma_i,
    \label{eq:sage_span}
\end{equation}
where $\sigma(\cdot)$ denotes the sigmoid function, $\phi_{\gamma}$ is the existing $1\times1$ convolution in the Gaussian generator, and $d_{\max}$ is the maximum ray span. SAGE reuses this predicted span without introducing an additional prediction head.
We further define $t_k=k/(K-1)$, where $k\in\{0,\ldots,K-1\}$ indexes the depth hypotheses. The geometric and semantic depths are defined as
\begin{equation}
    d^{g}_{i,k}
    =
    \widehat{d}_i+(t_k-\rho)\Delta_i,
    \qquad
    d^{s}_{i,k}
    =
    \widehat{d}_i+t_k\Delta_i,
    \label{eq:sage_depth}
\end{equation}
where $\rho\in[0,1)$ controls the camera-facing shift. Accordingly,
$d^{g}_{i,k}$ spans
$[\widehat{d}_i-\rho\Delta_i,
\widehat{d}_i+(1-\rho)\Delta_i]$,
providing support on both sides of the estimated surface, whereas
$d^{s}_{i,k}$ preserves the original interval
$[\widehat{d}_i,\widehat{d}_i+\Delta_i]$. The resulting offset between the geometric and semantic depth hypotheses is $d^{s}_{i,k}-d^{g}_{i,k}=\rho\Delta_i$, which adapts to the predicted ray span rather than using a fixed spatial displacement. The asymmetric allocation is motivated by the spatial distribution of indoor occupancy. While a short camera-facing extension compensates for moderate depth overestimation, a larger behind-surface span is required to cover potentially occupied regions caused by object interiors and occlusion. Under a fixed number of Gaussian hypotheses and a fixed ray span, symmetric expansion would reduce the geometric support available behind the estimated surface. We therefore allocate a smaller proportion of the ray span to the camera-facing side and retain most of the support behind the surface.

Although asymmetric expansion improves geometric coverage, directly using the expanded geometric centers for semantic aggregation may introduce additional semantic misalignment. Geometric centers represent
uncertain occupancy hypotheses, whereas language-aligned features encode semantic evidence derived from image observations. Shifting their aggregation locations together with the geometric centers may propagate object semantics into neighboring structural regions, particularly near object--structure boundaries \cite{p9}. To preserve the original semantic localization while allowing geometric expansion, we adopt a dual-center design by individually back-projecting the two depth
sets into world coordinates:
\begin{equation}
    \boldsymbol{\mu}^{g}_{i,k}
    =
    \mathbf{T}_{cw}\!\left(d^{g}_{i,k}\mathbf{r}_i\right),
    \qquad
    \boldsymbol{\mu}^{s}_{i,k}
    =
    \mathbf{T}_{cw}\!\left(d^{s}_{i,k}\mathbf{r}_i\right),
    \label{eq:sage_centers}
\end{equation}
where $\mathbf{T}_{cw}$ denotes the transformation from camera
coordinates to world coordinates.
The Gaussian-to-voxel aggregator $\mathcal{A}$ uses
$\boldsymbol{\mu}^{g}_{i,k}$ to construct the occupancy field and
$\boldsymbol{\mu}^{s}_{i,k}$ to aggregate the associated
language-aligned features:
\begin{equation}
\begin{aligned}
    \mathbf{O}
    &=
    \mathcal{A}\!\left(
    \left\{
    \boldsymbol{\mu}^{g}_{i,k},
    \boldsymbol{\Sigma}_{i,k},
    \alpha_{i,k}
    \right\}_{i,k}
    \right),\\
    \mathbf{F}
    &=
    \mathcal{A}\!\left(
    \left\{
    \boldsymbol{\mu}^{s}_{i,k},
    \boldsymbol{\Sigma}_{i,k},
    \alpha_{i,k},
    \mathbf{f}_{i,k}
    \right\}_{i,k}
    \right).
\end{aligned}
\label{eq:sage_aggregation}
\end{equation}

The geometric and semantic paths share all Gaussian attributes except their aggregation centers. Rather than maintaining two independent sets of Gaussians, SAGE assigns two aggregation centers to each Gaussian primitive. It therefore introduces neither additional Gaussian primitives nor trainable parameters, while improving geometric support and preserving the spatial alignment of image-derived semantics. 

\subsection{Multi-view Attraction-aware Semantic Calibration}

SAGE preserves the original semantic localization during geometric expansion, but structural bias may still be encoded in Gaussian semantic features due to occlusion and ambiguous object--structure boundaries. Neighboring views provide complementary observations that can help identify such unreliable structural responses. MASC therefore identifies Gaussians whose own semantic responses favor structural
categories while consistent multi-view and region-level evidence supports non-structural categories, and selectively calibrates these conflicting responses during training.

For each Gaussian feature $\mathbf{f}_{i,k}$, using the cosine-based
language score $s_c(\cdot)$ for category $c$, we define its structural
score, non-structural score, and prediction margin as
\begin{equation}
\begin{gathered}
\begin{aligned}
    s^{s}_{i,k}
    &=\max_{c\in\mathcal{C}_{s}}s_c(\mathbf{f}_{i,k}),
    &\qquad
    s^{ns}_{i,k}
    &=\max_{c\in\mathcal{C}_{ns}}s_c(\mathbf{f}_{i,k}),
\end{aligned}\\[-1pt]
    m^{\mathrm{pred}}_{i,k}
    =s^{ns}_{i,k}-s^{s}_{i,k}.
\end{gathered}
\label{eq:masc_prediction_margin}
\end{equation}
A negative margin indicates that the Gaussian favors structural categories, making it a potential calibration candidate. Whether this structural response is unreliable is further determined by complementary semantic evidence from neighboring views.

For each training image, we sample neighboring posed views from a candidate frame pool to obtain complementary semantic observations. For each neighboring view $v$, we project the geometric center $\boldsymbol{\mu}^{g}_{i,k}$ into the image plane and determine its visibility using a Gaussian-front criterion:
\begin{equation}
    d^{g}_{i,k,v}
    -\kappa\sigma^{z}_{i,k,v}
    \leq
    \widetilde{\mathbf{D}}_v(\mathbf{u}^{g}_{i,k,v})
    +\tau_d,
    \label{eq:masc_visibility}
\end{equation}
where $d^{g}_{i,k,v}$ and $\mathbf{u}^{g}_{i,k,v}$ denote the projected depth and image coordinate of the geometric center, respectively, $\sigma^{z}_{i,k,v}$ is the Gaussian standard deviation along the depth axis of view $v$, and $\widetilde{\mathbf{D}}_v$ denotes the rendered depth map. The parameters $\kappa$ and $\tau_d$ control the Gaussian
extent and depth tolerance, respectively. 

\paragraph{Footprint-level evidence}
For visible Gaussians, we project the semantic center
$\boldsymbol{\mu}^{s}_{i,k}$ onto the frozen Trident feature
map~\cite{p4}. To account for the spatial extent of each
Gaussian, we approximate its projected footprint radius as
\begin{equation}
    r_{i,k,v} =
    \operatorname{clip}\left(
    \beta_{fp}\frac{\max(\mathbf{a}_{i,k})}{d^{s}_{i,k,v}}
    \bar{f}_v,\,
    r_{\min},r_{\max}
    \right),
    \label{eq:masc_footprint}
\end{equation}
where $\mathbf{a}_{i,k}$ denotes the three Gaussian scales,
$d^{s}_{i,k,v}$ is the projected semantic depth,
$\bar{f}_v$ is the average focal length, and $\beta_{fp}$ controls
the footprint size. We sample features at the projected
semantic center and four axis-aligned offsets at distance
$r_{i,k,v}$ using bilinear interpolation.
The five sampled features are averaged and normalized to
obtain the footprint-level evidence
$\mathbf{z}^{\mathrm{fp}}_{i,k,v}$.

\paragraph{Region-level evidence}
To complement local footprint features, we employ
SAM~\cite{p28} to obtain region-level semantic evidence.
Each projected semantic center is associated with a SAM
region through a pixel-wise mask index map.
Overlapping masks are resolved by prioritizing smaller
regions to retain fine-grained object boundaries.
For the associated region, we average its normalized
Trident features and normalize the resulting vector to
obtain $\mathbf{z}^{\mathrm{reg}}_{i,k,v}$.
Regions with insufficient feature samples or missing
mask associations are excluded from region-level
evidence extraction.

The two evidence sources provide complementary semantic
cues. Footprint-level evidence preserves local spatial
correspondence but may be sensitive to projection errors
and mixed boundary features, whereas region-level evidence
provides more coherent object-level context but may suffer
from inaccurate region segmentation. Their joint agreement
therefore provides a more conservative criterion for
identifying structural attraction. For $e\in\{\mathrm{fp},\mathrm{reg}\}$, the evidence
margin is
\begin{equation}
    m^{e}_{i,k,v}
    =
    \max_{c\in\mathcal{C}_{ns}}s_c(\mathbf{z}^{e}_{i,k,v})
    -
    \max_{c\in\mathcal{C}_{s}}s_c(\mathbf{z}^{e}_{i,k,v}).
    \label{eq:masc_evidence_margin}
\end{equation}

Let $\mathcal{V}^{e}_{i,k}$ denote the valid visible neighboring views that provide evidence of type $e$. For each evidence type, we define a binary cross-view consistency gate $q^{e}_{i,k}$ to verify whether
non-structural support is sufficient:
\begin{equation}
    q^{e}_{i,k}
    =
    \mathbb{I}\!\left[
    |\mathcal{V}^{e}_{i,k}|\geq N_{\min}
    \land
    \sum_{v\in\mathcal{V}^{e}_{i,k}}
    \mathbb{I}[m^{e}_{i,k,v}>0]
    \geq
    \eta_e|\mathcal{V}^{e}_{i,k}|
    \right],
    \label{eq:masc_evidence_gate}
\end{equation}
where $N_{\min}$ is the minimum number of visible views and $\eta_e$ is the required agreement ratio. After excluding Gaussians with opacity below the threshold $\tau_{\alpha}$ or semantic centers outside the valid scene range $\Omega$, we construct the calibration candidate set as
\begin{equation}
    \mathcal{Q}
    =
    \left\{
    (i,k)\mid
    m^{\mathrm{pred}}_{i,k}<0,\;
    q^{\mathrm{fp}}_{i,k}q^{\mathrm{reg}}_{i,k}=1
    \right\},
    \label{eq:masc_candidate}
\end{equation}
where the candidate set is constructed from the
remaining valid Gaussians. Thus, calibration is applied
only when both evidence types consistently contradict
the structural prediction. 

\paragraph{Attraction-aware calibration}
Although consistent multi-view evidence can help identify
unreliable structural responses, it may remain ambiguous
about the exact non-structural category, particularly for
semantically related indoor objects such as \emph{chair},
\emph{table}, and \emph{furniture}. Assigning fine-grained pseudo labels could therefore introduce additional inter-class confusion.
Instead, MASC performs group-level directional calibration
by applying the following ranking loss to the selected
Gaussian candidates:
\begin{equation}
    \mathcal{L}_{\mathrm{MASC}}
    =
    \frac{1}{|\mathcal{Q}|+\epsilon}
    \sum_{(i,k)\in\mathcal{Q}}
    \left[
    s^{s}_{i,k}
    -
    \operatorname{sg}\!\left(s^{ns}_{i,k}\right)
    \right]_{+},
    \label{eq:masc_loss}
\end{equation}
where $[x]_{+}=\max(0,x)$ and $\operatorname{sg}(\cdot)$ denotes
stop-gradient. By treating the non-structural score as a detached reference, MASC directly penalizes unsupported structural responses
without explicitly optimizing the Gaussian feature toward
a potentially noisy fine-grained category prototype.
This design alleviates structural attraction while
retaining flexibility for subsequent open-vocabulary
category decoding.

MASC constructs calibration signals solely from image-derived
vision--language evidence and geometric visibility, without
requiring voxel-wise 3D semantic annotations.
The calibration is performed exclusively during training,
and no additional multi-view calibration branch is required
during single-image inference.

\subsection{Contrastive Set-Valued Taxonomy Decoder}

\paragraph{From single prototypes to semantic sets}
After Gaussian-to-voxel aggregation, CSTD decodes each normalized language-aligned voxel feature $\mathbf{f}$ into the target taxonomy. Conventional open-vocabulary decoding represents each category $c$ with a normalized text embedding $\mathbf{t}_c$ and scores a normalized voxel feature $\mathbf{f}$ by
$s^{\mathrm{single}}_c(\mathbf{f})=\cos(\mathbf{f},\mathbf{t}_c)$. This assumption is restrictive for broad indoor categories such as \emph{furniture}, which encompass visually and
semantically diverse concepts, including cabinets, shelves,
and bookcases. A single text prototype may provide
insufficient semantic coverage for such diverse object
appearances, making their voxel features susceptible to
competing category responses. CSTD therefore represents
each category using a semantic support set $\mathcal{B}_c$,
which retains the original category prototype and
incorporates complementary fine-grained semantic concepts.

\paragraph{Visually supported vocabulary construction}
For each target category $c$, we first collect a set of
fine-grained candidate concepts from a general object
vocabulary according to their semantic association with
$c$. To ensure their relevance to indoor scenes, we employ
a frozen Trident~\cite{p4} to obtain dense semantic
responses for these concepts on training images.
Candidate concepts are retained based on spatial response
confidence, connected-region size, and region-level
semantic scores. The visually supported concepts are
then collected across training scenes to construct the
category-specific candidate vocabulary $\mathcal{V}_c$. 

\paragraph{Taxonomy-contrastive concept selection}
All candidate concepts and taxonomy labels are encoded
using the same frozen text encoder. Let $q\in\mathcal{V}_c$ denote a candidate fine-grained concept for the target category $c\in\mathcal{C}$, and let $\mathbf{t}_q$ and $\mathbf{t}_c$ be their normalized text embeddings. For each category $j\in\mathcal{C}\setminus\{c\}$, $\mathbf{t}_j$ denotes its
normalized text embedding. We define
\begin{equation}
\begin{gathered}
\begin{aligned}
    a(q,c)
    &=\cos(\mathbf{t}_q,\mathbf{t}_c),
    &\qquad
    n(q,c)
    &=\max_{j\in\mathcal{C}\setminus\{c\}}
      \cos(\mathbf{t}_q,\mathbf{t}_j),
\end{aligned}\\[-1pt]
    m(q,c)=a(q,c)-n(q,c),\\[-1pt]
    \widetilde{\mathcal{V}}_c
    =
    \left\{
    q\in\mathcal{V}_c
    \mid
    a(q,c)\geq\eta_{\mathrm{pos}},
    \;
    m(q,c)\geq\eta_{\mathrm{mar}}
    \right\}.
\end{gathered}
\label{eq:concept_selection}
\end{equation}
Here, $a(q,c)$ measures target compatibility, $n(q,c)$ is the maximum similarity between candidate $q$ and any competing target category, and $m(q,c)$ is the resulting contrastive margin. The thresholds $\eta_{\mathrm{pos}}$ and $\eta_{\mathrm{mar}}$ control semantic relevance and taxonomy discrimination, respectively. A slightly negative contrastive-margin threshold allows highly relevant concepts with mild semantic overlap between related categories to be retained, while the target compatibility threshold ensures sufficient semantic relevance to the intended category. From $\widetilde{\mathcal{V}}_c$, we first exclude concepts that match other target category names or
belong to a predefined exclusion list. To encourage semantic diversity within each support set, we iteratively select concepts according to a
redundancy-aware contrastive score:
\begin{equation}
    m_{\mathrm{div}}(q,c)
    =
    m(q,c)
    -
    \beta_{div}
    \max_{p\in\mathcal{S}_c}
    \cos(\mathbf{t}_q,\mathbf{t}_p),
    \label{eq:diversity_selection}
\end{equation}
where $\mathcal{S}_c$ denotes the concepts already selected for category $c$, and $\beta_{div}$ controls the redundancy penalty. The redundancy term is set to zero when $\mathcal{S}_c$ is empty.
At each iteration, the remaining concept with the
highest score is selected until $K_{\max}$ fine-grained
concepts are retained or no eligible concept remains. The resulting fine-grained concept set is denoted by $\mathcal{Q}_c$. All semantic support sets are constructed offline using only the training scenes, without accessing voxel-wise 3D semantic annotations or information from test scenes. Once constructed, these support sets remain fixed throughout training and evaluation.

\paragraph{Set-valued taxonomy decoding}
We form
$\mathcal{B}_c=\{\mathbf{t}_c\}\cup
\{\mathbf{t}_q\mid q\in\mathcal{Q}_c\}$
and apply size-normalized log-mean-exp (SNLME) pooling~\cite{p29}:
\begin{equation}
    s^{\mathrm{set}}_c(\mathbf{f})
    =
    \tau\log
    \left[
    \frac{1}{|\mathcal{B}_c|}
    \sum_{\mathbf{t}\in\mathcal{B}_c}
    \exp\left(
    \frac{\cos(\mathbf{f},\mathbf{t})}{\tau}
    \right)
    \right],
    \label{eq:set_decoding}
\end{equation}
where $\tau$ controls the aggregation smoothness. Maximum pooling may be overly sensitive to a single noisy concept, whereas mean pooling may dilute strongly matched fine-grained semantic modes. SNLME provides
a smooth compromise between these two aggregation strategies, allowing highly relevant concepts to contribute more strongly to the category score. The normalization by $|\mathcal{B}_c|$ removes the explicit score bias toward larger support sets.

For inference-time queries, CSTD uses the constructed semantic support set when the queried category matches an existing category name. For novel categories or categories without eligible supporting concepts, CSTD uses the original category text embedding as a singleton support set, naturally reducing to single-prototype decoding without requiring support set reconstruction or model retraining.

\subsection{Training Objectives and Inference}

We retain the training objectives of the underlying
Gaussian-based occupancy framework~\cite{p9,p1},
including surface-depth regression, rendered
language-feature alignment, binary occupancy prediction,
semantic scaling, and geometric regularization.
The baseline objective is formulated as
\begin{equation}
\begin{aligned}
    \mathcal{L}_{\mathrm{base}}
    ={}&
    \lambda_{\mathrm{dep}}\mathcal{L}_{\mathrm{dep}}
    +\lambda_{\mathrm{align}}\mathcal{L}_{\mathrm{align}}\\
    &+\lambda_{\mathrm{focal}}\mathcal{L}_{\mathrm{focal}}
    +\lambda_{\mathrm{lov}}\mathcal{L}_{\mathrm{lov}}\\
    &+\lambda_{\mathrm{sem}}\mathcal{L}_{\mathrm{sem}}
    +\lambda_{\mathrm{geo}}\mathcal{L}_{\mathrm{geo}},
\end{aligned}
\label{eq:base_loss}
\end{equation}
where $\mathcal{L}_{\mathrm{dep}}$ supervises the predicted
surface depth using ground-truth depth maps, and
$\mathcal{L}_{\mathrm{align}}$ minimizes the cosine distance
between rendered Gaussian features and image-derived
language-aligned features. $\mathcal{L}_{\mathrm{focal}}$
and $\mathcal{L}_{\mathrm{lov}}$ supervise binary voxel
occupancy through focal and Lovasz losses, respectively.
$\mathcal{L}_{\mathrm{sem}}$ and $\mathcal{L}_{\mathrm{geo}}$
enforce class-wise and geometric scaling constraints on
binary occupancy predictions. None of these objectives
requires voxel-wise 3D semantic annotations. Since SAGE and CSTD introduce no additional training objectives, we incorporate the attraction-aware calibration loss of MASC into the baseline objective:
\begin{equation}
    \mathcal{L}
    =
    \mathcal{L}_{\mathrm{base}}
    +
    \lambda_{\mathrm{masc}}w(t)\mathcal{L}_{\mathrm{MASC}},
    \label{eq:overall_loss}
\end{equation}
where $\lambda_{\mathrm{masc}}$ controls the contribution
of the calibration loss, and $t\in[0,1]$ denotes the
normalized training progress. To avoid premature
semantic calibration based on unreliable Gaussian
predictions during early training, we progressively
activate MASC using a piecewise linear schedule:
\begin{equation}
    w(t)=
    \begin{cases}
        0, & t<t_{\mathrm{start}},\\[3pt]
        \dfrac{t-t_{\mathrm{start}}}
        {t_{\mathrm{end}}-t_{\mathrm{start}}},
        & t_{\mathrm{start}}\leq t<t_{\mathrm{end}},\\[6pt]
        1, & t\geq t_{\mathrm{end}}.
    \end{cases}
    \label{eq:masc_schedule}
\end{equation}
This schedule allows the model to establish initial
geometric and semantic representations before
progressively introducing attraction-aware calibration.

At inference, STAROcc takes a single RGB image as input
and initializes Gaussian primitives using SAGE.
The encoded Gaussians are aggregated into voxel-wise
occupancy probabilities and language-aligned features
using their geometric and semantic centers, respectively.
CSTD subsequently decodes the semantic features of
occupied voxels to produce the final open-vocabulary
occupancy map. Since MASC is used exclusively during
training, the inference process requires neither
neighboring views nor additional semantic calibration.

\section{Experiments}

\subsection{Experimental Setup}

\paragraph{Dataset and metrics}
We evaluate STAROcc on Occ-ScanNet, built from indoor scenes in
ScanNet~\cite{p35}. The full Occ-ScanNet dataset and the
Occ-ScanNet-mini subset contain 45,755/19,764 and 5,504/2,376
training/test frames, respectively~\cite{p2}, covering 11 occupied
categories and an empty class. To further evaluate open-vocabulary generalization, we conduct zero-shot evaluation on ReplicaOcc~\cite{p26}, covering 51 semantic categories, of which 42 lie outside the Occ-ScanNet taxonomy. Training uses binary occupancy annotations, ground-truth depth maps, and image-derived
vision--language supervision. Voxel-wise 3D semantic
annotations are used only for evaluation.
We report occupancy IoU, semantic mIoU, and the SAR
defined in Eq.~\eqref{eq:sar}.

\paragraph{Implementation details}
Input images are resized to $480\times640$.
Depth Anything V2~\cite{p3} with a ViT-B backbone
provides monocular depth priors, and frozen
Trident~\cite{p4} with CLIP ViT-B/16 extracts
language-aligned features.
For SAGE, we set $K=8$, $\rho=0.15$, and
$d_{\max}=5.0$\,m.
For MASC, five neighboring posed views are sampled
from ten candidate frames, with $N_{\min}=2$,
$\eta_{\mathrm{fp}}=\eta_{\mathrm{reg}}=2/3$,
and $\tau_{\alpha}=0.01$.
The calibration loss weight is set to
$\lambda_{\mathrm{masc}}=0.003$ and is progressively
activated from 30\% to 40\% of training.
For CSTD, we set $\eta_{\mathrm{pos}}=0.70$,
$\eta_{\mathrm{mar}}=-0.05$,
$\beta_{\mathrm{div}}=0.05$, and $\tau=0.07$,
retaining at most eight fine-grained concepts
per category.
Models on Occ-ScanNet-mini and Occ-ScanNet Full
are trained for 20 and 10 epochs, respectively,
on four NVIDIA RTX A6000 GPUs using AdamW with
an initial learning rate of $2\times10^{-4}$,
a weight decay of $0.01$, a backbone learning-rate
multiplier of $0.1$, and a batch size of 2 per GPU.

\begin{table*}[t]
\centering
\caption{
Occupancy prediction results on the full Occ-ScanNet dataset.
Closed-vocabulary methods use voxel-wise 3D semantic
supervision, whereas open-vocabulary methods do not access
3D semantic labels during training.
The best results among the compared open-vocabulary methods
are highlighted in bold.
}
\label{tab:main_results}
{\small
\setlength{\tabcolsep}{3.5pt}
\renewcommand{\arraystretch}{1.12}
\resizebox{\textwidth}{!}{%
\begin{tabular}{l|c|ccccccccccc|c}
\toprule

\textbf{Method}
& \textbf{IoU$\uparrow$}
& \classheader{clsCeiling}{Ceiling}
& \classheader{clsFloor}{Floor}
& \classheader{clsWall}{Wall}
& \classheader{clsWindow}{Window}
& \classheader{clsChair}{Chair}
& \classheader{clsBed}{Bed}
& \classheader{clsSofa}{Sofa}
& \classheader{clsTable}{Table}
& \classheader{clsTV}{Television}
& \classheader{clsFurniture}{Furniture}
& \classheader{clsObjects}{Objects}
& \textbf{mIoU$\uparrow$} \\

\midrule
\multicolumn{14}{@{}l}{
\textit{Closed-vocabulary methods with 3D semantic supervision}
} \\
\midrule

TPVFormer~\cite{p5}
& 33.39
& 6.96 & 32.97 & 14.41 & 9.10
& 24.01 & 41.49 & 45.44 & 28.61
& 10.66 & 35.37 & 25.31
& 24.94 \\

GaussianFormer~\cite{p6}
& 40.91
& 20.70 & 42.00 & 23.40 & 17.40
& 27.00 & 44.30 & 44.80 & 32.70
& 15.30 & 36.70 & 25.00
& 29.93 \\

MonoScene~\cite{p7}
& 41.60
& 15.17 & 44.71 & 22.41 & 12.55
& 26.11 & 27.03 & 35.91 & 28.32
& 6.57 & 32.16 & 19.84
& 24.62 \\

ISO~\cite{p2}
& 42.16
& 19.88 & 41.88 & 22.37 & 16.98
& 29.09 & 42.43 & 42.00 & 29.60
& 10.62 & 36.36 & 24.61
& 28.71 \\

SurroundOcc~\cite{p8}
& 42.52
& 18.90 & 49.30 & 24.80 & 18.00
& 26.80 & 42.00 & 44.10 & 32.90
& 18.60 & 36.80 & 26.90
& 30.83 \\

EmbodiedOcc~\cite{p9}
& 53.55
& 39.60 & 50.40 & 41.40 & 31.70
& 40.90 & 55.00 & 61.40 & 44.00
& 36.10 & 53.90 & 42.20
& 45.15 \\

EmbodiedOcc++~\cite{p10}
& 54.90
& 36.40 & 53.10 & 41.80 & 34.40
& 42.90 & 57.30 & 64.10 & 45.20
& 34.80 & 54.20 & 44.10
& 46.20 \\

RoboOcc~\cite{p11}
& 56.48
& 45.36 & 53.49 & 44.35 & 34.81
& 43.38 & 56.93 & 63.35 & 46.35
& 36.12 & 55.48 & 44.78
& 47.67 \\

SplatSSC~\cite{p12}
& 62.27
& 48.93 & 59.06 & 48.22 & 38.46
& 47.49 & 56.93 & 67.81 & 49.55
& 42.19 & 60.56 & 45.87
& 51.37 \\

\midrule
\multicolumn{14}{@{}l}{
\textit{Open-vocabulary methods without 3D semantic supervision}
} \\
\midrule

POP-3D~\cite{p13}
& 35.32
& 0.00 & 23.89 & 16.59 & 0.01
& 4.62 & 8.65 & 2.01 & 7.61
& 0.00 & 2.14 & 0.08
& 5.96 \\

LOcc~\cite{p14}
& 36.70
& 0.00 & 24.40 & 17.37 & 1.83
& 9.31 & 10.73 & 23.42 & 11.29
& 0.01 & 3.15 & 0.19
& 9.25 \\

LegoOcc~\cite{p1}
& 59.50
& 17.81 & 41.65 & 28.52 & 18.91
& 19.32 & 33.05 & 34.92 & 19.16
& 5.36 & 5.88 & 6.94
& 21.05 \\

\rowcolor{oursblue}
\textbf{STAROcc (Ours)}
& \textbf{62.29}
& \textbf{30.40}
& \textbf{44.40}
& \textbf{30.80}
& \textbf{20.70}
& \textbf{22.90}
& \textbf{34.30}
& \textbf{39.20}
& \textbf{22.90}
& \textbf{6.50}
& \textbf{18.20}
& \textbf{7.20}
& \textbf{25.23} \\

\bottomrule
\end{tabular}%
}
}
\end{table*}

\begin{figure}[t]
    \centering
    \includegraphics[width=\linewidth]{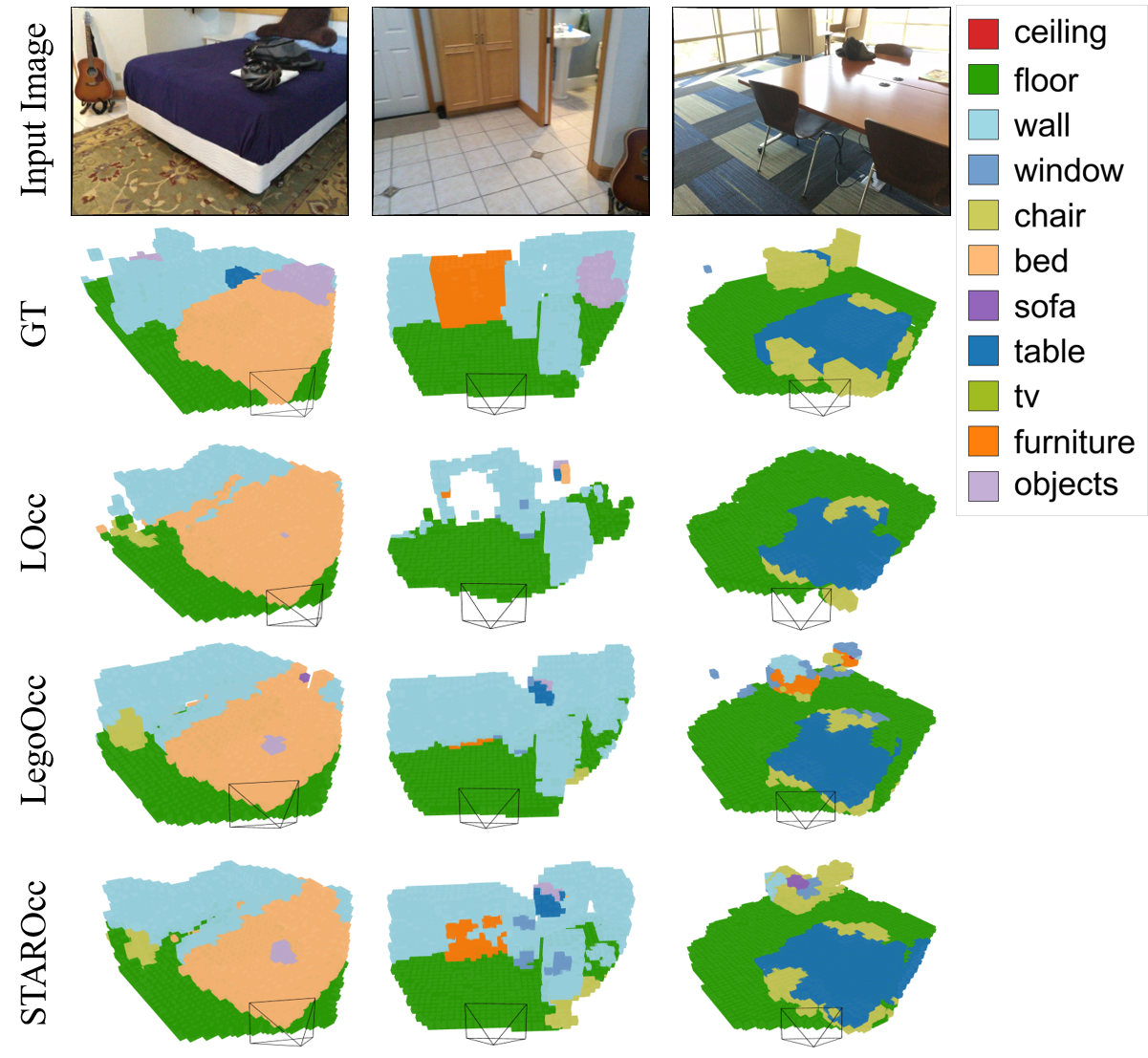}
    \caption{
    Qualitative comparison under the standard
    11-class taxonomy of Occ-ScanNet.
    }
    \label{fig:qualitative_closed}
\end{figure}

\begin{figure*}[!t]
    \centering
    \includegraphics[width=0.9\linewidth]{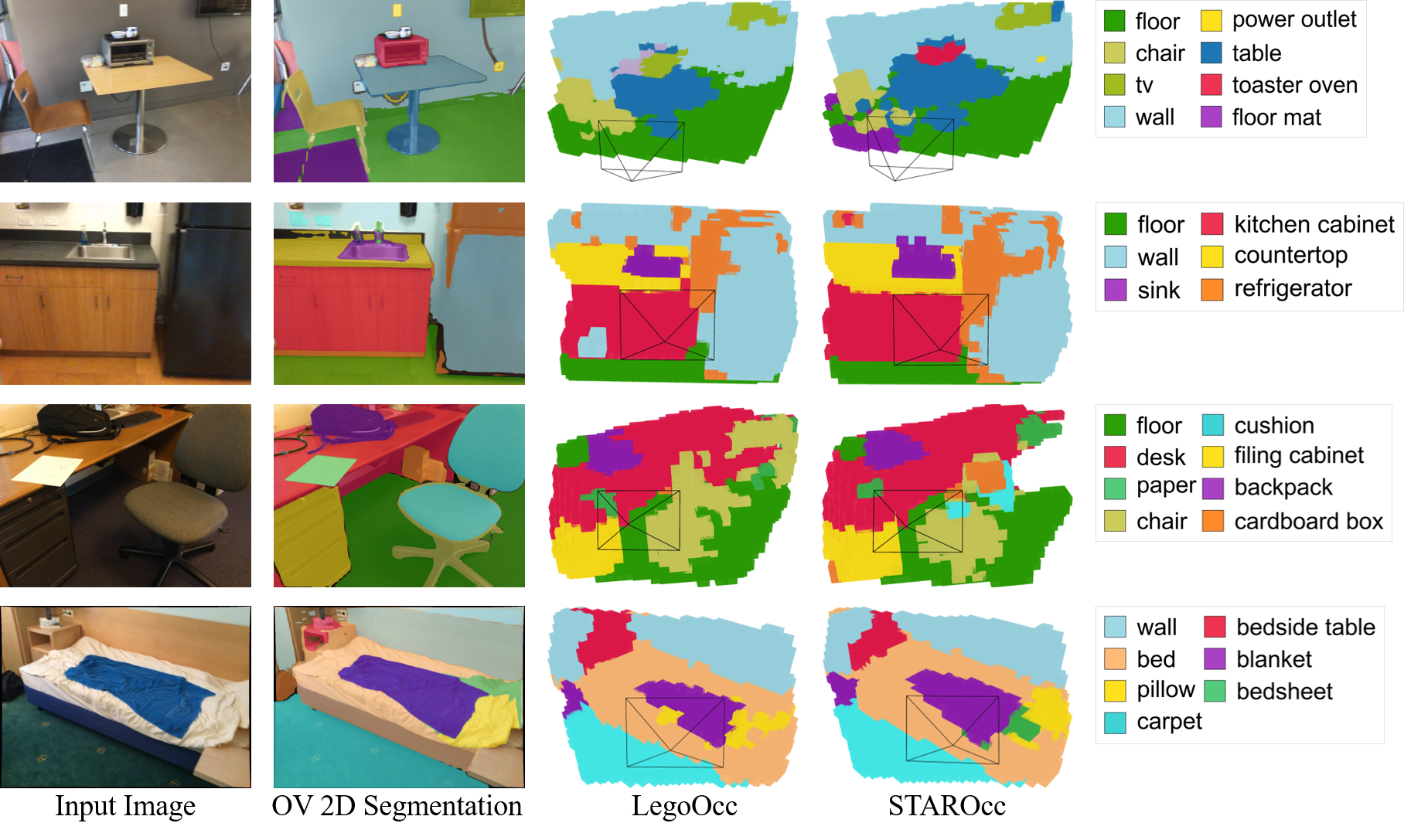}
    \caption{
Qualitative open-vocabulary occupancy comparison on representative
Occ-ScanNet scenes. From left to right: input image, VLM-generated
open-vocabulary 2D segmentation, LegoOcc, and STAROcc. STAROcc better
recovers non-structural objects near dominant surfaces and covers more
scene-specific concepts.
}
    \label{fig:qualitative_open}
\end{figure*}

\subsection{Main Results}

\begin{figure}[t]
    \centering
    \includegraphics[width=0.95\linewidth]
    {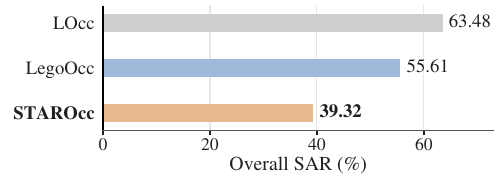}
    \caption{
    Comparison of overall structural attraction
    rates on the full Occ-ScanNet dataset.
    Lower values indicate less structural
    semantic attraction.
    }
    \label{fig:overall_sar}
\end{figure}

As shown in Table~\ref{tab:main_results}, without
voxel-wise 3D semantic supervision, STAROcc achieves
$62.29$ IoU and $25.23$ mIoU on the full Occ-ScanNet
dataset, outperforming LegoOcc by $2.79$ and $4.18$
points, respectively. STAROcc improves semantic IoU
across all 11 occupied categories, with particularly
large gains on \emph{ceiling} ($+12.59$),
\emph{furniture} ($+12.32$), \emph{sofa} ($+4.28$),
and \emph{table} ($+3.74$).
Moreover, STAROcc achieves comparable occupancy IoU
to the fully supervised SplatSSC.
As shown in Fig.~\ref{fig:overall_sar}, STAROcc
reduces the overall SAR from $55.61\%$ to $39.32\%$
compared with LegoOcc, demonstrating improved occupancy
prediction and reduced structural semantic attraction.
We further evaluate STAROcc on the Occ-ScanNet-mini
subset to investigate its effectiveness under
a reduced training data scale.
As shown in Table~\ref{tab:mini_results},
STAROcc achieves $63.54$ IoU and $24.25$ mIoU,
outperforming LegoOcc by $2.69$ and $3.36$ points,
respectively. Semantic improvements are observed
in 9 of the 11 occupied categories, with particularly
large gains on \emph{furniture} ($+14.10$),
\emph{sofa} ($+5.96$), and \emph{table} ($+5.94$).
These results demonstrate the consistent effectiveness
of STAROcc across different dataset scales.

\begin{table*}[t]
\centering
\caption{
Open-vocabulary occupancy prediction results on
the Occ-ScanNet-mini subset. All methods are trained
without voxel-wise 3D semantic supervision.
The best results among the compared methods
are highlighted in bold.
}
\label{tab:mini_results}
{\small
\setlength{\tabcolsep}{3.5pt}
\renewcommand{\arraystretch}{1.12}
\resizebox{\textwidth}{!}{%
\begin{tabular}{l|c|ccccccccccc|c}
\toprule

\textbf{Method}
& \textbf{IoU$\uparrow$}
& \classheader{clsCeiling}{Ceiling}
& \classheader{clsFloor}{Floor}
& \classheader{clsWall}{Wall}
& \classheader{clsWindow}{Window}
& \classheader{clsChair}{Chair}
& \classheader{clsBed}{Bed}
& \classheader{clsSofa}{Sofa}
& \classheader{clsTable}{Table}
& \classheader{clsTV}{Television}
& \classheader{clsFurniture}{Furniture}
& \classheader{clsObjects}{Objects}
& \textbf{mIoU$\uparrow$} \\

\midrule

POP-3D~\cite{p13}
& 34.71
& 0.00 & 22.18 & 16.01 & 0.00
& 4.68 & 8.71 & 1.92 & 7.53
& 0.00 & 2.02 & 0.03
& 5.73 \\

LOcc~\cite{p14}
& 35.29
& 0.00 & 23.86 & 16.98 & 1.55
& 9.42 & 10.21 & 22.90 & 11.33
& 0.00 & 2.76 & 0.11
& 9.01 \\

LegoOcc~\cite{p1}
& 60.85
& 17.62 & 40.95 & 28.43 & 18.76
& 19.01 & 32.86 & 34.57 & 19.23
& \textbf{5.18} & 5.99 & \textbf{7.20}
& 20.89 \\

\rowcolor{oursblue}
\textbf{STAROcc (Ours)}
& \textbf{63.54}
& \textbf{20.04}
& \textbf{41.51}
& \textbf{30.48}
& \textbf{20.07}
& \textbf{21.48}
& \textbf{37.24}
& \textbf{40.53}
& \textbf{25.17}
& 4.08
& \textbf{20.09}
& 6.06
& \textbf{24.25} \\

\bottomrule
\end{tabular}%
}
}
\end{table*}

\subsection{Open-Vocabulary Generalization}

\paragraph{Zero-shot evaluation protocol}
To evaluate the generalization capability of STAROcc
beyond the Occ-ScanNet taxonomy, we conduct zero-shot
transfer experiments on the subset of ReplicaOcc.
Both LegoOcc and STAROcc are directly evaluated using
their Occ-ScanNet-trained models without fine-tuning.

\paragraph{Cross-dataset generalization results}
Table~\ref{tab:zero_shot} presents ten
novel categories that exhibit consistent improvements
across evaluation subsets.
These categories encompass diverse indoor concepts,
ranging from fine-grained furniture and small objects
to objects adjacent to structural surfaces.
Notably, STAROcc improves the semantic IoU of
\emph{pillow}, \emph{nightstand}, and \emph{shelf}
to $12.91$, $2.38$, and $2.35$, respectively.
These results demonstrate that the semantic benefits
of STAROcc extend beyond the original taxonomy under
cross-dataset transfer.

\begin{table}[t]
\centering
\caption{
Zero-shot semantic IoU (\%) on the novel
categories of ReplicaOcc. 
}
\label{tab:zero_shot}
{\small
\setlength{\tabcolsep}{10pt}
\renewcommand{\arraystretch}{1.08}
\begin{tabular}{lcc}
\toprule
\textbf{Novel Category}
& \textbf{LegoOcc}
& \textbf{STAROcc} \\
\midrule
Pillow     & 8.85 & \textbf{12.91} \\
Nightstand & 0.60 & \textbf{2.38}  \\
Shelf      & 0.94 & \textbf{2.35}  \\
Rug        & 1.97 & \textbf{2.88}  \\
Bottle     & 0.04 & \textbf{0.86}  \\
Lamp       & 0.69 & \textbf{1.49}  \\
Bench      & 0.18 & \textbf{0.89}  \\
Vase       & 0.00 & \textbf{0.38}  \\
Desk       & 0.15 & \textbf{0.50}  \\
Wall-plug  & 0.40 & \textbf{0.66}  \\
\bottomrule
\end{tabular}
}
\end{table}

\subsection{Qualitative Results}

Fig.~\ref{fig:qualitative_closed} and
Fig.~\ref{fig:qualitative_open} present qualitative
comparisons under the standard Occ-ScanNet taxonomy
and scene-specific open-vocabulary category sets,
respectively. Under the standard taxonomy, STAROcc
better separates non-structural objects from dominant
walls and floors, producing more complete object
regions with clearer semantic boundaries.
Under scene-specific vocabularies, STAROcc recovers
more diverse fine-grained concepts and produces
more spatially coherent semantic predictions.
These qualitative results complement the quantitative
improvements in mIoU and SAR, illustrating the
effectiveness of STAROcc in mitigating structural
semantic attraction.

\subsection{Ablation Study}

\begin{table}[t]
\centering
\caption{
Progressive component ablation of STAROcc on
the Full and Mini scales of Occ-ScanNet.
}
\label{tab:component_ablation}
{\small
\setlength{\tabcolsep}{3pt}
\renewcommand{\arraystretch}{1.08}
\begin{tabular}{ccc|cc|ccc}
\toprule
\multicolumn{3}{c|}{Components}
& \multicolumn{2}{c|}{Full}
& \multicolumn{3}{c}{Mini} \\
\cmidrule(lr){1-3}
\cmidrule(lr){4-5}
\cmidrule(lr){6-8}
\textbf{SAGE}
& \textbf{MASC}
& \textbf{CSTD}
& \textbf{IoU$\uparrow$}
& \textbf{mIoU$\uparrow$}
& \textbf{IoU$\uparrow$}
& \textbf{mIoU$\uparrow$}
& \textbf{SAR$\downarrow$} \\
\midrule
& & 
& 59.48 & 21.02
& 60.90 & 20.99 & 53.80 \\

\checkmark & &
& 61.28 & 21.57
& 62.23 & 21.47 & 49.56 \\

\checkmark & \checkmark &
& \textbf{62.29} & 23.61
& \textbf{63.54} & 22.18 & 43.17 \\

\checkmark & \checkmark & \checkmark
& \textbf{62.29} & \textbf{25.23}
& \textbf{63.54} & \textbf{24.25} & \textbf{39.92} \\

\bottomrule
\end{tabular}
}
\end{table}

\paragraph{Progressive component ablation}
To verify the contribution of each module, we retrained the model with a different random seed and re-evaluated SAGE, MASC, and CSTD under identical settings.
As shown in Table~\ref{tab:component_ablation},
the three components progressively improve occupancy
and semantic prediction on both dataset scales.
SAGE improves geometric reconstruction, yielding
occupancy IoU gains of $1.80$ and $1.33$ on the
Full and Mini scales, respectively.
MASC further improves both occupancy IoU and
semantic mIoU through attraction-aware feature
calibration.
CSTD consistently enhances semantic prediction
without altering occupancy IoU, achieving mIoU
gains of $1.62$ and $2.07$, respectively.
Overall, STAROcc improves IoU/mIoU by
$2.81$/$4.21$ on Full and $2.64$/$3.26$ on Mini.
Moreover, the SAR on Mini progressively decreases
from $53.80\%$ to $39.92\%$, demonstrating the
complementary effects of the three components
in mitigating structural semantic attraction.

\begin{figure}[t]
    \centering
    \includegraphics[width=\linewidth]
    {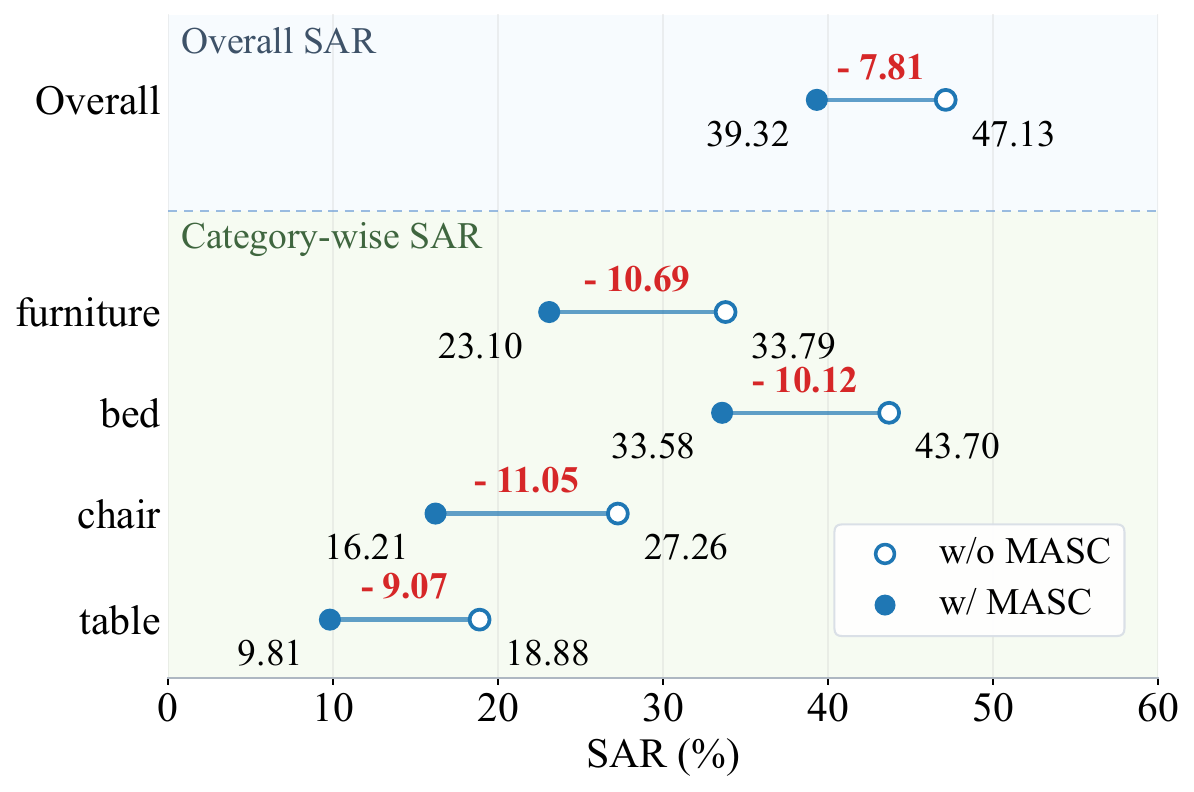}
    \caption{
    Overall and category-wise SAR on the full
    Occ-ScanNet dataset with and without MASC.
    }
    \label{fig:ssa_analysis}
\end{figure}

\begin{table}[t]
\centering
\caption{
Controlled ablation of the key designs in SAGE,
MASC, and CSTD on the full Occ-ScanNet dataset.
}
\label{tab:controlled_analysis}
{\small
\setlength{\tabcolsep}{4.5pt}
\renewcommand{\arraystretch}{1.08}
\begin{tabular}{l|l|ccc}
\toprule
\textbf{Module}
& \textbf{Variant}
& \textbf{IoU$\uparrow$}
& \textbf{mIoU$\uparrow$}
& \textbf{SAR (\%)$\downarrow$} \\
\midrule

\multirow{2}{*}{SAGE}
& Single center
& \textbf{62.29} & 24.37 & 43.91 \\
& Dual center
& \textbf{62.29} & \textbf{25.23} & \textbf{39.32} \\

\midrule

\multirow{3}{*}{MASC}
& Single-view evidence
& 61.63 & 23.87 & 44.77 \\
& Multi-view w/o SAM
& 61.46 & 24.51 & 41.80 \\
& Multi-view + SAM
& \textbf{62.29} & \textbf{25.23} & \textbf{39.32} \\

\midrule

\multirow{2}{*}{CSTD}
& Single prototype
& \textbf{62.29} & 23.54 & 45.62 \\
& Set-valued decoder
& \textbf{62.29} & \textbf{25.23} & \textbf{39.32} \\

\bottomrule
\end{tabular}
}
\end{table}

\paragraph{Semantic anchoring with SAGE}
We compare single- and dual-center designs under identical geometric expansion, MASC, and CSTD settings. As shown in
Table~\ref{tab:controlled_analysis}, the dual-center design leaves
occupancy IoU unchanged, while improving mIoU from $24.37$ to $25.23$ and reducing SAR from $43.91$ to $39.32$. These results indicate that decoupling geometric and semantic centers allows geometric expansion
without compromising semantic localization, thereby mitigating structural semantic attraction while preserving occupancy accuracy.

\paragraph{Attraction correction with MASC}
As shown in Table~\ref{tab:controlled_analysis},
introducing multi-view evidence improves mIoU
from $23.87$ to $24.51$ and reduces SAR from
$44.77$ to $41.80$.
Further incorporating SAM-based region evidence
improves IoU and mIoU to $62.29$ and $25.23$,
respectively, while reducing SAR to $39.32$.
These results demonstrate the complementary
benefits of multi-view consistency and
region-level semantic evidence.

Fig.~\ref{fig:ssa_analysis} further shows that
incorporating MASC reduces overall SAR from
$47.13$ to $39.32$, with reductions of
$9.07$--$11.05$ points across four representative
non-structural categories.

\paragraph{Set-valued decoding with CSTD}
Using the same checkpoint and voxel features, set-valued decoding leaves occupancy IoU unchanged, while improving mIoU from $23.54$ to $25.23$ and reducing SAR from $45.62$ to $39.32$. These results demonstrate that contrastively selected semantic support sets improve category matching and mitigate structural semantic attraction without modifying the learned voxel features or occupancy predictions.

\subsection{Hyperparameter and Component Analysis}

Unless otherwise specified, the following analyses
are conducted on the Occ-ScanNet-mini subset using
the complete STAROcc configuration, with all other
settings fixed when examining individual design choices.

\begin{figure}[t]
    \centering
    \includegraphics[width=\linewidth]
    {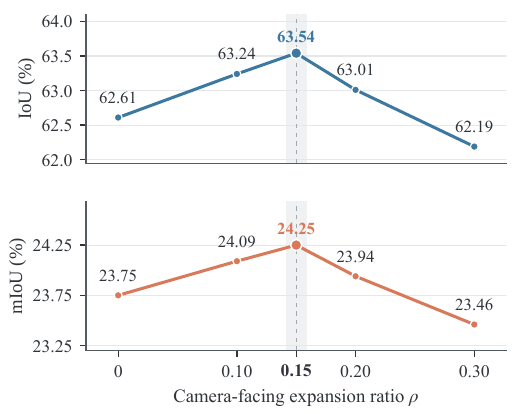}
    \caption{
    Sensitivity analysis of the camera-facing expansion
    ratio $\rho$ on the Occ-ScanNet-mini subset.
    }
    \label{fig:sage_ratio}
\end{figure}

\paragraph{Effect of asymmetric expansion ratio}
We investigate the effect of the camera-facing
expansion ratio $\rho$ in SAGE while keeping all
other settings fixed. As shown in
Fig.~\ref{fig:sage_ratio}, both IoU and mIoU initially
increase with $\rho$ and reach their highest values
at $\rho=0.15$, outperforming one-sided initialization
($\rho=0$) by $0.93$ and $0.50$ points, respectively.
Further increasing $\rho$ gradually degrades
performance, potentially due to reduced geometric
support behind the estimated surface.
These results support the asymmetric expansion design,
which balances robustness to depth overestimation
and geometric coverage of occluded regions.

\begin{table}[t]
\centering
\caption{
Semantic calibration statistics of MASC
for two representative training batches.
}
\label{tab:masc_diagnostics}
{\small
\setlength{\tabcolsep}{6pt}
\renewcommand{\arraystretch}{1.08}
\begin{tabular}{l|cc}
\toprule
\textbf{Diagnostic}
& \textbf{Batch A}
& \textbf{Batch B} \\
\midrule
Selection ratio (\%) & 0.186 & 1.079 \\
Prediction margin & $-0.0288$ & $-0.0214$ \\
Footprint margin & $+0.0516$ & $+0.0207$ \\
SAM-region margin & $+0.0486$ & $+0.0256$ \\
\bottomrule
\end{tabular}
}
\end{table}

\paragraph{Analysis of semantic calibration}
As shown in Table~\ref{tab:masc_diagnostics},
MASC selects only $0.186\%$ and $1.079\%$ of the
initial candidates in two representative training
batches, respectively. The selected Gaussians exhibit
negative mean prediction margins but positive mean
footprint and SAM-region margins, illustrating how
MASC selectively identifies structurally biased
responses that conflict with multi-view semantic evidence.

\begin{figure*}[t]
    \centering
    \includegraphics[width=\linewidth]
    {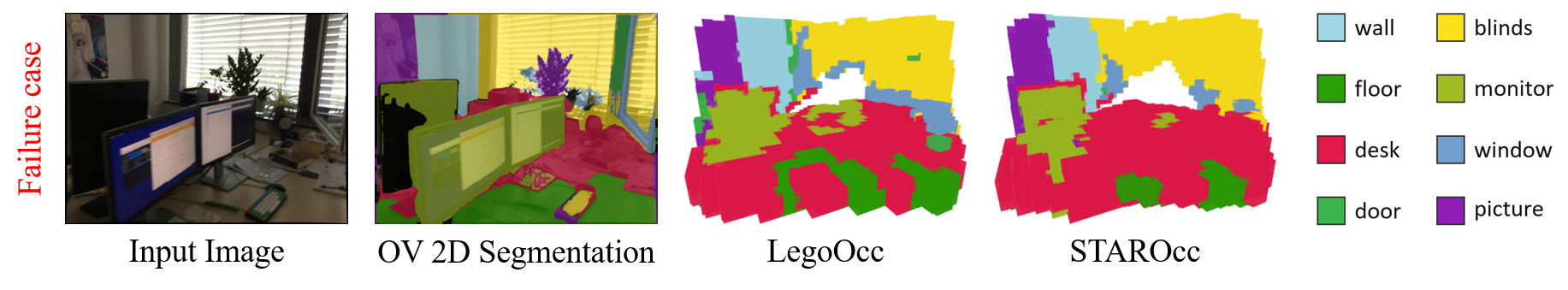}
    \caption{
    A representative failure case involving strong
    backlighting and luminous displays, where
    incomplete geometry and inaccurate semantic
    boundaries remain.
    }
    \label{fig:failure_cases}
\end{figure*}

\begin{figure}[t]
    \centering
    \includegraphics[width=\linewidth]
    {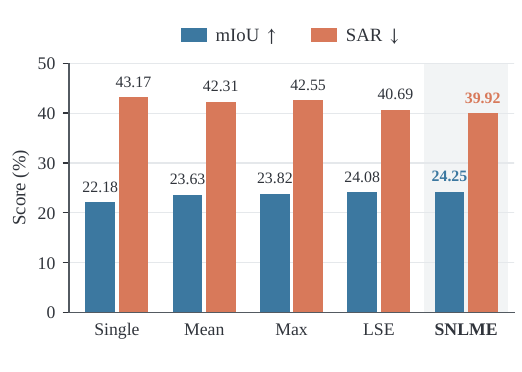}
    \caption{
    Comparison of category-level decoding rules
    on the Occ-ScanNet-mini subset using the same
    checkpoint and voxel features.
    }
    \label{fig:cstd_pooling}
\end{figure}

\paragraph{Effect of set-valued pooling strategies}
We compare different category-level decoding rules
using the same checkpoint and voxel features.
All set-valued variants share identical semantic
support sets, allowing us to isolate the effect
of the pooling operator.
As shown in Fig.~\ref{fig:cstd_pooling}, all
set-valued variants improve mIoU over single-prototype
decoding, demonstrating the benefit of representing
categories with multiple semantic modes.
Mean pooling may dilute strongly matched concepts,
whereas max pooling is sensitive to individual
noisy responses.
Compared with conventional log-sum-exp pooling,
SNLME further improves mIoU by $0.17$ points
and reduces SAR by $0.77$ points.
Overall, SNLME improves mIoU from $22.18$ to $24.25$
and reduces SAR from $43.17\%$ to $39.92\%$ compared
with single-prototype decoding, supporting the
effectiveness of size-normalized set-valued decoding.

\subsection{Structural Semantic Attraction Analysis}

To examine whether the reduction in SAR corresponds
to correct semantic recovery, we identify voxels
with ground-truth labels outside $\mathcal{C}_s$
that are misclassified as walls or floors by LegoOcc
and examine their corresponding predictions by
STAROcc. As shown in Table~\ref{tab:ssa_recovery},
across all 2,376 test frames of Occ-ScanNet-mini,
STAROcc correctly recovers 184,004 out of 1,427,953
originally attracted voxels, yielding an overall
recovery rate of $12.89\%$. Correct semantic recovery
is observed across all nine non-attractor categories,
with particularly large numbers of recovered voxels
for \emph{furniture} and \emph{table}.

Notably, although \emph{ceiling} is excluded from
the dominant attractor set $\mathcal{C}_s$, it is
itself susceptible to attraction toward walls and
floors. STAROcc reduces its category-wise SAR from
$19.41\%$ to $10.90\%$ and correctly recovers
$43.24\%$ of its originally attracted voxels.
These results provide direct voxel-level evidence
that mitigating structural semantic attraction
contributes to correct semantic recovery.

\begin{table}[t]
\centering
\caption{
Category-wise semantic recovery on Occ-ScanNet-mini.
Attracted denotes the number of voxels misclassified
as walls or floors by LegoOcc, and Recovered denotes
those restored to their ground-truth categories by
STAROcc.
}
\label{tab:ssa_recovery}
{\small
\setlength{\tabcolsep}{3pt}
\renewcommand{\arraystretch}{1.12}
\begin{tabular}{lrrr}
\toprule
\textbf{Category} &
\textbf{Attracted} &
\textbf{Recovered} &
\textbf{Recovery (\%)} \\
\midrule

\textcolor{clsCeiling}{\rule{1ex}{1ex}}\, Ceiling
& 2,604 & 1,126 & 43.24 \\

\textcolor{clsWindow}{\rule{1ex}{1ex}}\, Window
& 18,758 & 1,411 & 7.52 \\

\textcolor{clsChair}{\rule{1ex}{1ex}}\, Chair
& 148,276 & 17,745 & 11.97 \\

\textcolor{clsBed}{\rule{1ex}{1ex}}\, Bed
& 96,950 & 20,669 & 21.32 \\

\textcolor{clsSofa}{\rule{1ex}{1ex}}\, Sofa
& 59,250 & 8,872 & 14.97 \\

\textcolor{clsTable}{\rule{1ex}{1ex}}\, Table
& 264,328 & 55,223 & 20.89 \\

\textcolor{clsTV}{\rule{1ex}{1ex}}\, TV
& 1,611 & 577 & 35.82 \\

\textcolor{clsFurniture}{\rule{1ex}{1ex}}\, Furniture
& 661,945 & 74,278 & 11.22 \\

\textcolor{clsObjects}{\rule{1ex}{1ex}}\, Objects
& 174,231 & 4,103 & 2.35 \\

\midrule
\rowcolor{oursgray}
\textbf{Overall} &
\textbf{1,427,953} &
\textbf{184,004} &
\textbf{12.89} \\
\bottomrule
\end{tabular}
}
\end{table}

\begin{table}[t]
\centering
\caption{
Efficiency comparison on a single NVIDIA RTX 4090
GPU with a batch size of 1.
}
\label{tab:efficiency}
{\small
\setlength{\tabcolsep}{4pt}
\renewcommand{\arraystretch}{1.12}
\begin{tabular}{lccc}
\toprule
\textbf{Method}
& \textbf{Params. (M)$\downarrow$}
& \textbf{Latency (ms)$\downarrow$}
& \textbf{FPS$\uparrow$} \\
\midrule

EmbodiedOcc~\cite{p9}
& 133.60 & 105.49 & 9.48 \\

SplatSSC~\cite{p12}
& 133.86 & 81.23 & 12.31 \\

LegoOcc~\cite{p1}
& \textbf{99.77}
& \textbf{45.62}
& \textbf{21.92} \\

\rowcolor{oursorange}
\textbf{STAROcc (Ours)}
& \textbf{99.77}
& 48.61
& 20.57 \\

\bottomrule
\end{tabular}
}
\end{table}

\subsection{Efficiency Analysis}
As shown in Table~\ref{tab:efficiency}, STAROcc
maintains the same parameter count as LegoOcc
($99.77$M), with only $2.99$\,ms of additional
inference latency. Despite this minor overhead,
STAROcc achieves $20.57$ FPS while improving
occupancy IoU and semantic mIoU by $2.79$ and
$4.18$ points, respectively. It also remains
faster and more parameter-efficient than
EmbodiedOcc and SplatSSC. The additional inference cost comes from dual-center aggregation in SAGE and set-valued decoding in CSTD,
while MASC introduces no inference-time overhead.
These results demonstrate that STAROcc improves
occupancy prediction with limited additional
computational cost and no additional trainable
parameters.

\subsection{Failure Cases and Limitations}

Despite its effectiveness in mitigating structural
semantic attraction, STAROcc remains sensitive to
challenging optical conditions. As illustrated in
Fig.~\ref{fig:failure_cases}, monitors near strongly
illuminated windows or displaying luminous content
may be only partially recovered. Reflections,
transparent surfaces, and strong backlighting can
degrade depth estimation and image-derived semantic
features, leading to incomplete geometry and
inaccurate semantic boundaries. Moreover, STAROcc
inherits the localization errors and semantic
ambiguities of frozen vision--language models.
When reliable semantic evidence is unavailable,
recovering complete 3D object semantics remains
challenging. Improving robustness to challenging
optical conditions and noisy visual semantic
evidence is an important direction for future work.

\section{Conclusion}
In this paper, we presented STAROcc, an indoor open-vocabulary
occupancy prediction framework that systematically addresses
structural semantic attraction across geometric modeling,
semantic feature learning, and category decoding.
Specifically, SAGE decouples geometric and semantic centers
to enhance geometric coverage while preserving image-aligned
semantic localization. MASC exploits consistent multi-view
and region-level evidence to selectively correct structurally
biased Gaussian features. CSTD constructs discriminative
semantic support sets to improve fine-grained semantic
coverage and inter-class discrimination.
Together, these components establish a unified framework
for mitigating structural semantic attraction without
introducing additional trainable parameters or requiring
voxel-wise 3D semantic supervision.
Extensive experiments on Occ-ScanNet and ReplicaOcc
demonstrate the effectiveness and open-vocabulary
generalization capability of STAROcc, with substantial
improvements in semantic prediction and reduced structural
attraction. Future work will explore more robust geometric
and semantic representations and extend attraction-resistant
modeling to temporal indoor scene understanding.

\bibliographystyle{IEEEtran}
\bibliography{main}

\vfill

\end{document}